\ifdefined\pdftexversion\pdfoutput=1\fi
\documentclass[10pt,a4paper]{article}

\usepackage{iftex}
\ifPDFTeX
  \usepackage[T1]{fontenc}
  \usepackage[utf8]{inputenc}
\else
  \PassOptionsToPackage{no-math}{fontspec}
\fi
\usepackage{libertine}
\usepackage[libertine]{newtxmath}
\ifPDFTeX
  \usepackage[scaled=0.85]{beramono}
\else
\fi
\usepackage[a4paper, hmargin=2.2cm, vmargin=2.4cm]{geometry}
\usepackage{microtype}
\usepackage{parskip}
\usepackage{amsmath}
\usepackage{bm}
\ifPDFTeX\else
  \AtBeginDocument{\renewcommand{\mathbf}[1]{\text{\normalfont\bfseries #1}}}
\fi
\usepackage{graphicx}
\usepackage[table]{xcolor}
\usepackage{booktabs}
\usepackage{float}
\usepackage{tabularx}
\usepackage{caption}
\usepackage{enumitem}
\usepackage{fancyhdr}
\usepackage{titlesec}
\usepackage{tikz}
\usetikzlibrary{positioning, arrows.meta}
\usepackage{pgfplots}
\pgfplotsset{compat=1.18}
\usepackage[numbers, sort&compress]{natbib}
\usepackage[hidelinks]{hyperref}
\usepackage[capitalise, noabbrev]{cleveref}

\definecolor{accent}{HTML}{237A58}
\definecolor{ink}{HTML}{1F241F}
\definecolor{rust}{HTML}{C4552D}
\definecolor{deepgreen}{HTML}{153C2C}
\colorlet{oursbg}{accent!12}

\hypersetup{colorlinks=true, linkcolor=accent, citecolor=accent, urlcolor=accent}
\color{ink}

\setlist{leftmargin=1.6em, itemsep=0.1em}

\titleformat{\section}{\large\bfseries\color{accent}}{\thesection}{0.8em}{}
\titleformat{\subsection}{\normalsize\bfseries}{\thesubsection}{0.8em}{}
\titleformat{\subsubsection}{\normalsize\itshape}{\thesubsubsection}{0.8em}{}

\DeclareRobustCommand{\texttt}[1]{{\ttfamily\hyphenchar\font=45\relax #1}}
\newcommand{\papertitle}{Blink's Awakening: A Recipe for Fast Static Embedding Models}

\fancypagestyle{plain}{\fancyhf{}\fancyfoot[C]{\thepage}}

\hypersetup{pdftitle={\papertitle}, pdfauthor={Stéphan Tulkens, Thomas van Dongen}}

\begin{document}

\thispagestyle{plain}
\begin{center}
  \includegraphics[height=0.8cm]{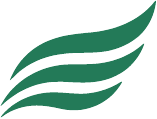}\par
  \vspace{0.25cm}
  {\fontsize{20}{25}\selectfont\bfseries \papertitle\par}
  \vspace{\dimexpr0.1cm+7pt\relax}
  {\fontsize{12.5}{15}\selectfont Technical Report for blink-8M, blink-multilingual-64M and blink-code-16M\par}
  \vspace{0.4cm}
  {\fontsize{11}{13.5}\selectfont Stéphan Tulkens \hspace{1.2em} Thomas van Dongen\par}
  \vspace{0.05cm}
  {\fontsize{9.5}{11.5}\selectfont\color{gray!70!black} Minish\par}
  \vspace{0.05cm}
  {\fontsize{11}{13.5}\selectfont \{firstname\}@minish.ai}
\end{center}
\vspace{0.4cm}
\begin{list}{}{\leftmargin=1.2cm\rightmargin=1.2cm\parsep=0pt\listparindent=0pt}
\item[]\fontsize{9.5}{11.8}\selectfont
{\centering\bfseries Abstract\par}
\vspace{0.2em}
Static embedding models represent a text as the mean of its token vectors. With no attention or feed-forward layers, they are orders of magnitude faster than transformer encoders while retaining strong retrieval and similarity performance. We present three static models: \texttt{blink-8M} (English, 7.7M parameters), \texttt{blink-multilingual-64M} (100+ languages, 64.0M parameters), and \texttt{blink-code-16M} (code retrieval, 16.0M parameters), all trained with the same recipe. For each model, we train a domain-specific greedy tokenizer, initialize the embeddings via teacher lookup with PCA and SIF weighting, distill sentence embeddings from a transformer teacher, train contrastively with in-batch and domain-matched hard negatives, and, finally, use model averaging. Across all three domains, the resulting models outperform existing similar-sized static embeddings on a variety of tasks. We also report cross-domain ablations examining which design choices transfer across modalities.
\par\vspace{0.6em}
{\color{gray!35}\rule{\linewidth}{0.4pt}}\par\vspace{0.2em}
\raisebox{-0.25em}{\includegraphics[height=1.2em]{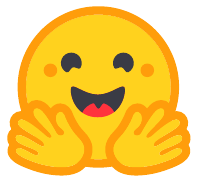}}\hspace{0.6em}\href{https://huggingface.co/minishlab/blink-8M}{\texttt{blink-8M}}\hspace{1.2em}\href{https://huggingface.co/minishlab/blink-multilingual-64M}{\texttt{blink-multilingual-64M}}\hspace{1.2em}\href{https://huggingface.co/minishlab/blink-code-16M}{\texttt{blink-code-16M}}
\end{list}
\vspace{0.4cm}

\section{Introduction}

A static embedding model, as the name implies, has no active parameters; all its parameters are contained in embedding tables. To embed a text, the model tokenizes it, looks up one vector per token, and averages those vectors. There is no attention, no feed-forward network, and no positional encoding. Static embedding models are, quite literally, the fastest possible embedders; they do not spend any flops on computing any state beyond selecting and averaging tokens.

The main trade-off is that static models are \emph{uncontextualized}; they cannot tell the two senses of \emph{bank} apart, or recognize that \emph{not good} flips the polarity of \emph{good}. They work anyway because, for most retrieval and similarity tasks, the surrounding tokens carry enough signal on their own. This is reflected in their performance: Recent static models retain a surprising fraction of transformer quality at a fraction of the compute \citep{aarsen2025static, bekkostatic, lattice, tokenlearn}.

This paper describes \emph{blink}, a training recipe for static embedding models, and three models trained with it across different domains, teachers, and benchmarks:

\begin{itemize}
\item
  \textbf{\href{https://huggingface.co/minishlab/blink-8M}{blink-8M}}: English, 30,000-token vocabulary, 7.7M parameters. Scores 55.34 on MTEB(eng, v2) and 46.72 on decontaminated BEIR, ahead of \href{https://huggingface.co/erikkaum/lattice-retrieval}{lattice-retrieval} and \href{https://huggingface.co/hotchpotch/bekko-static-embedding-v1}{bekko-static-embedding-v1} at 256 dimensions.
\item
  \textbf{\href{https://huggingface.co/minishlab/blink-multilingual-64M}{blink-multilingual-64M}}: 100+ languages, 250,000-token vocabulary, 64.0M parameters. Scores 51.59 on MMTEB at 256 dimensions, 3.2 points above bekko-static-embedding-v1 at 256 dimensions and 1.4 points above it at 1024 dimensions.
\item
  \textbf{\href{https://huggingface.co/minishlab/blink-code-16M}{blink-code-16M}}: code retrieval, 62,500-token vocabulary, 16.0M parameters. Scores 46.82 on CoIR (up from 40.67 for its predecessor \href{https://huggingface.co/minishlab/potion-code-16M-v2}{potion-code-16M-v2}) and 34.67 on RTEB(Code).
\end{itemize}

The recipe combines three lines of prior work: a domain-trained tokenizer \citep{bekkostatic}, a teacher-distilled starting point \citep{tokenlearn}, and contrastive training with in-batch and hard negatives \citep{aarsen2025static, lattice}, followed by a weight average \citep{wortsman2022soups}. All three models use 256 dimensions with mean pooling, and each was trained on a single consumer GPU.

Running the same recipe across English, multilingual text, and code gives us a natural replication test. Choices that help in all three domains are likely to be general properties of static model training, as opposed to properties of a single model, language, modality, or dataset. We first define the model family (\cref{sec:static}) and describe the prior static models we build on (\cref{sec:related}), then present the shared recipe (\cref{sec:recipe}) and our evaluation setup (\cref{sec:eval}). We then present the benchmark results for all three models (\cref{sec:results}), followed by cross-domain ablations (\cref{sec:ablations}). Per-model training specifics, and detailed ablation tables are collected in the appendix.

\section{Static embedding models}\label{sec:static}

A static embedding model consists of a tokenizer and an embedding matrix \(\mathbf{E} \in \mathbb{R}^{|V| \times d}\). Given a text \(x\) tokenized into \(t_{1},\ldots,t_{n}\), its embedding is the mean of its token vectors:
\begin{equation}
e(x) = \frac{1}{n}\sum_{i = 1}^{n}\mathbf{E}_{t_{i}},
\label{eq:mean}
\end{equation}
followed by L2 normalization. Since there are no parameters outside \(\mathbf{E}\), the model size is \(|V| \times d\). Any per-token transformation (such as scalar token weights, a global linear map, or a language-specific offset) can be folded directly into \(\mathbf{E}\) at zero inference cost.

After L2 normalization, the overall scale of \(e(x)\) (including the \(1/n\) factor) cancels out; only the relative norms of the tokens matter. Writing \(w_{t} = \left\| \mathbf{E}_{t} \right\|\) and \(\hat{\mathbf{E}}_{t} = \mathbf{E}_{t}/w_{t}\) makes this explicit:
\begin{equation}
e(x) = \frac{1}{n}\sum_{i = 1}^{n}w_{t_{i}}\hat{\mathbf{E}}_{t_{i}}.
\label{eq:weighted_mean}
\end{equation}

As such, even though we optimize \(\mathbf{E}\) directly rather than parameterizing \(\mathbf{w}\) and \(\hat{\mathbf{E}}\) separately, the model uses token norms as learned term weights, down-weighting stopwords and up-weighting discriminative terms. Put another way, we can view static embedding models training as jointly training of the direction of every token, which modulates meaning and token similarity, and norm, which governs each token's importance in the weighted mean.

\section{Related work}\label{sec:related}

Our recipe builds most directly on three recent static models, all of which share the architecture of \cref{eq:mean} and are trained contrastively from a random initialization. Sentence Transformers' static models \citep{aarsen2025static} introduced this approach, and both \texttt{lattice-retrieval} \citep{lattice} and \texttt{bekko-static-embedding-v1} \citep{bekkostatic} extend it.

\subsection{Sentence Transformers static embeddings}

\citet{aarsen2025static} trains static embedding models directly with a contrastive objective. Earlier models, such as Model2Vec \citep{model2vec}, were instead obtained by distilling a pre-trained sentence encoder. Two models are released: \texttt{static-retrieval-mrl-en-v1} for English retrieval and \texttt{static-similarity-mrl-multilingual-v1} for multilingual similarity. Both reuse an existing BERT vocabulary (\texttt{bert-base-uncased} and \texttt{bert-base-multilingual-uncased}), use 1024 dimensions, and start from randomly initialized embeddings. Training uses Multiple Negatives Ranking Loss (MNRL) \citep{henderson2017mnrl} with in-batch negatives, wrapped in a Matryoshka loss \citep{kusupati2022matryoshka} so that the embeddings can be truncated to smaller dimensions. Models are trained for a single epoch with a batch size of 2048 and a learning rate of 0.2. The English training mix consists of public pair datasets chosen not to overlap with BEIR, so that BEIR remains zero-shot.

\subsection{lattice}

\texttt{lattice-retrieval} \citep{lattice} keeps the architecture and objective of \texttt{static-retrieval-mrl-en-v1}: the 30,522-token BERT-uncased vocabulary, 1024 dimensions, random initialization, and MNRL with Matryoshka dimensions from 32 to 1024. Its contribution is in the data and in a second training stage. Stage 1 trains on roughly 660M query-document pairs from LightOn's curated pre-training collection \citep{lighton, sourty2026denseonlateon}, after removing the MS MARCO, Quora, and DBpedia sources to avoid BEIR overlap. That is about eight times the data used for \texttt{static-retrieval-mrl-en-v1}. Each batch is drawn from a single source, so that in-batch negatives stay within one domain. Stage 2 continues from the stage-1 checkpoint for ten epochs on LightOn's English fine-tuning set (FiQA, NQ, HotpotQA, MS MARCO, FEVER, SQuAD v2, and TriviaQA). For each pair it keeps the top 50 mined negatives whose similarity is below 0.95 times the query-positive similarity, and it samples seven of them per example. On the 12-task decontaminated BEIR mean at 1024 dimensions, stage 1 raises the score from 43.34 for \texttt{static-retrieval-mrl-en-v1} to 45.81, and stage 2 raises it further to 47.49.

\subsection{bekko-static-embedding}

\texttt{bekko-static-embedding-v1} \citep{bekkostatic} applies the same contrastive, random-initialization approach to multilingual retrieval and adds a custom tokenizer. Its tokenizer is an uncased WordPiece vocabulary of 200,000 tokens. A 30,000-token English vocabulary is first trained on Wikipedia and FineWeb, then extended with tokens for 39 more languages while keeping the English token IDs fixed. This tokenizer was selected from eight candidates in a retrieval comparison and outperformed both the multilingual BERT and Gemma 2 vocabularies. The model has 1024 dimensions and uses no teacher. It is trained for one epoch with MNRL and Matryoshka dimensions from 32 to 1024, a batch size of 16,384, and a learning rate of 0.25. The training data is about 814M pairs drawn from 265 configurations of the unsupervised Bekko Embedding collection \citep{bekko2026}, which covers 40 languages and includes title-body pairs, question-answer pairs, generated queries, and translation pairs. The only translation source kept is NLLB English bitext. The model reaches 50.18 on MMTEB at 1024 dimensions, about three points above \texttt{static-similarity-mrl-multilingual-v1} and \texttt{potion-multilingual-128M}. The gain is largest on retrieval (49.96, against 41.21 and 37.86), while bitext mining is weaker than \texttt{static-similarity-mrl-multilingual-v1}.

\subsection{Relation to blink}

blink keeps the architecture and contrastive objective shared by all three models. It adopts bekko's practice of training a domain-specific tokenizer, and it adopts lattice's two-stage schedule with LightOn data and mined hard negatives for English. The multilingual model is trained on pairs sampled from the same Bekko Embedding collection. blink departs from these models in three ways. It starts from a teacher lookup followed by Knowledge Distillation \citep{tokenlearn} rather than from random vectors. It trains natively at 256 dimensions rather than at 1024 dimensions with Matryoshka truncation. Finally, it averages checkpoint weights after training. We compare against all three models at 256 dimensions in \cref{sec:results}.

\section{The blink recipe}\label{sec:recipe}

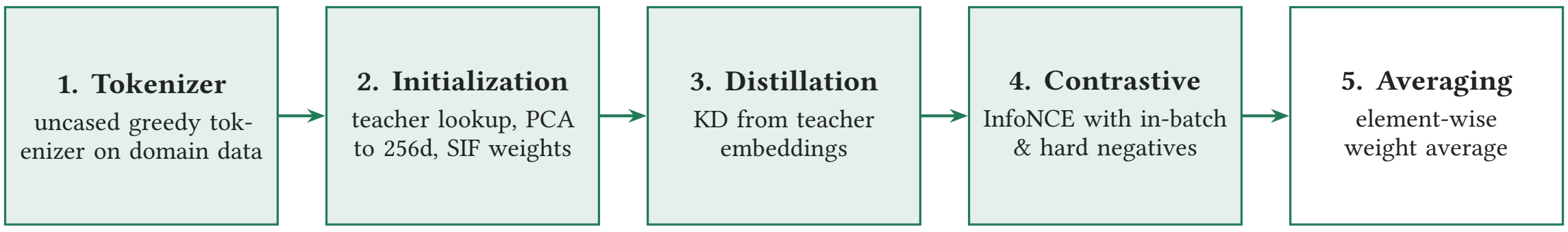
\begin{figure}[t]
\centering
\begin{tikzpicture}[
  stage/.style={draw=accent, line width=0.6pt, fill=accent!12, text width=2.35cm, minimum height=2.1cm, align=center, inner sep=4pt, font=\scriptsize},
  arr/.style={-{Stealth[length=5pt]}, accent, line width=0.8pt},
  node distance=0.45cm]
\node[stage] (s1) {\textbf{\footnotesize 1. Tokenizer}\\[0.3em] uncased greedy tokenizer on domain data};
\node[stage, right=of s1] (s2) {\textbf{\footnotesize 2. Initialization}\\[0.3em] teacher lookup, PCA to 256d, SIF weights};
\node[stage, right=of s2] (s3) {\textbf{\footnotesize 3. Distillation}\\[0.3em] KD from teacher embeddings};
\node[stage, right=of s3] (s4) {\textbf{\footnotesize 4. Contrastive}\\[0.3em] InfoNCE with in-batch \& hard negatives};
\node[stage, right=of s4, fill=white] (s5) {\textbf{\footnotesize 5. Averaging}\\[0.3em] element-wise weight average};
\foreach \a/\b in {s1/s2, s2/s3, s3/s4, s4/s5} \draw[arr] (\a) -- (\b);
\end{tikzpicture}
\caption{The blink pipeline. The four shaded stages are shared by all models; averaging differs slightly per domain. blink-8M adds a second contrastive stage with hard negatives after stage 4, and blink-multilingual-64M folds static language codes into the matrix after stage 5.}
\label{fig:pipeline}
\end{figure}

\Cref{fig:pipeline} summarizes the pipeline shared by all three models. It has five stages: training a domain tokenizer, initializing the embedding matrix via teacher lookup, distilling sentence embeddings from the teacher, training contrastively with in-batch and hard negatives, and weight averaging. \Cref{tab:recipe} lists the exact settings for each model; domain-specific adjustments are noted below and detailed in \cref{app:details}.

\subsection{Tokenizer}\label{sec:recipe-tokenizer}

For each model, we train an uncased greedy tokenizer\footnote{Hugging Face \texttt{tokenizers} calls this a WordPiece tokenizer, though its training algorithm is identical to BPE; the difference is greedy longest-match decoding at inference time.} on text drawn from that model's own training data rather than generic web text. We chose greedy tokenization because it is fast, easy to optimize, and supported across existing model2vec runtimes. Early checks with BPE and Unigram showed no meaningful score difference.

All three tokenizers share the same preprocessing pipeline, with small domain tweaks. The normalizer strips control characters, collapses whitespace to plain spaces, pads CJK ideographs with spaces, and lowercases the text; English and code also strip accents, whereas multilingual keeps them. The pretokenizer splits on whitespace and isolates every punctuation character as its own pretoken, so no token spans a space or punctuation mark.\footnote{In Hugging Face \texttt{tokenizers}, these correspond to \texttt{BertNormalizer} and \texttt{BertPreTokenizer}.}

We had to circumvent one implementation quirk of greedy tokenization in Hugging Face \texttt{tokenizers}: any pretoken longer than 100 characters is collapsed to a single \texttt{{[}UNK{]}}. For languages without spaces between words (such as Thai or Lao), long pretokens routinely exceed 100 characters. Our multilingual tokenizer therefore chunks pretokens every 100 characters. Because the pretokenizer pads CJK ideographs, we add 20k Chinese (mined using jieba \citep{sun2012jieba}) and 10k Japanese (mined using Sudachi \citep{takaoka2018sudachi}) words as whole tokens (\cref{app:ml-details}).

\begin{table}[t]
\centering
\footnotesize
\begin{tabularx}{\textwidth}{@{}l X X X@{}}
\toprule
& \textbf{blink-8M} & \textbf{blink-multilingual-64M} & \textbf{blink-code-16M} \\
\midrule
Vocabulary & 30,000 greedy & 250,000 greedy (v2) & 62,500 greedy \\
Tokenizer data & 32M English pairs & pairs + C4, script top-up, CJK words & CornStack + CoIR train \\
Parameters & 7.7M & 64.0M & 16.0M \\
Teacher & bge-base-en-v1.5 & bge-m3 & CodeRankEmbed \\
KD texts & 1.1M (C4) & 4.2M (multilingual C4) & 1.2M (CornStack) \\
Contrastive data & 96M LightOn pairs & 64M bekko pairs + NLLB & 4.5M triplets (CoIR + CornStack) \\
Epochs / Batch & 3 / 2048 & 2 / 4096 & 3 / 4096 \\
Learning rate & 0.2, constant & 0.05, cosine, 10\% warmup & 0.05, cosine, 10\% warmup \\
Temperature (\(\tau\)) & 0.03 & 0.05 & 0.05 \\
Hard negatives & stage 2: 1.57M \(\times\) 10 & where source provides them & mined, 1 per pair \\
Weight average & 0.3 stage 1 + 0.7 stage 2 & 0.2 KD + 0.8 contrastive & 0.2 KD + 0.8 contrastive \\
Post-hoc & none & language codes (\(\lambda = 0.05\)) & none \\
\bottomrule
\end{tabularx}
\caption{Training settings for the three released blink models. All models use 256 dimensions, mean pooling, and teacher-lookup initialization with PCA and SIF weighting.}
\label{tab:recipe}
\end{table}

\subsection{Initialization}

Each model starts from a teacher lookup, as in model2vec's \texttt{distill} \citep{model2vec}: every token's surface string (with continuning subword prefix stripped) is passed through the teacher encoder with mean pooling, reduced to 256 dimensions with PCA, and scaled by a smooth inverse frequency (SIF) weight \citep{arora2017sif}:
\begin{equation}
w_{t} = \frac{a}{a + p(t)},
\end{equation}
where \(p(t)\) is the empirical token frequency measured on the training corpus, and \(a = 0.001\). This down-weights frequent tokens before any gradient step is taken.

\subsection{Knowledge distillation}

We distill sentence-level semantics from the teacher using Knowledge Distillation (KD) \citep{tokenlearn}. Given texts \(x\) with precomputed teacher embeddings \(\mathbf{y}_{x}\), KD minimizes the cosine distance between a linear projection of \(e(x)\) and \(\mathbf{y}_{x}\). The linear head maps the 256-dimensional student into the teacher's dimension and is discarded after distillation; dropping it or replacing it with an MLP was neutral or slightly worse. The teachers are \href{https://huggingface.co/BAAI/bge-base-en-v1.5}{bge-base-en-v1.5} \citep{xiao2023bge} for English, \href{https://huggingface.co/BAAI/bge-m3}{bge-m3} \citep{chen2024bgem3} for multilingual, and \href{https://huggingface.co/nomic-ai/CodeRankEmbed}{CodeRankEmbed} \citep{suresh2024cornstack} for code.

\subsection{Contrastive training and hard negatives}

After distillation, we train with InfoNCE \citep{henderson2017mnrl, oord2018infonce} on \(\left( q_{i},d_{i} \right)\) pairs, optionally with one or more hard negatives \(n_{i}\):
\begin{equation}
\mathcal{L} = - \frac{1}{B}\sum_{i = 1}^{B}\log\frac{\exp(s\left( q_{i},d_{i} \right)/\tau)}{\sum_{j = 1}^{B}\exp(s\left( q_{i},d_{j} \right)/\tau) + \exp(s\left( q_{i},n_{i} \right)/\tau)},
\end{equation}
where \(s\) is cosine similarity, \(B\) is the batch size, and \(\tau\) is the temperature. Every batch is drawn from a single source dataset with no duplicate texts. We use Sentence Transformers \citep{reimers2019sbert}.

Hard negatives differ per domain:

\begin{itemize}
\item
  \textbf{English} adds a short second contrastive stage on LightOn's filtered English fine-tuning set \citep{sourty2026denseonlateonfullyopen} (1.57M queries across 9 retrieval datasets, 10 NV-Retriever-mined negatives per query \citep{moreira2024nvretriever}), following lattice-retrieval \citep{lattice}.
\item
  \textbf{Code} uses hard negatives throughout its single contrastive stage, combining 2.4M filtered triplets from CornStack \citep{suresh2024cornstack} with 2.09M triplets from the CoIR training splits \citep{li2024coir} whose negatives are mined by our own static model (\cref{sec:abl-negatives}). Both triplet sets are released on Hugging Face.
\item
  \textbf{Multilingual} uses only the negatives already bundled in its unsupervised pair sources (such as mMARCO \citep{bonifacio2021mmarco}). Adding a separate stage on bekko's hard-negative set \citep{bekko2026} hurt across the board because that set is mostly English.
\end{itemize}

\subsection{Weight averaging and post-hoc language codes}

After training, we average the embedding matrices \citep{wortsman2022soups}:
\begin{equation}
\mathbf{E} = \alpha\mathbf{E}^{(a)} + (1 - \alpha)\mathbf{E}^{(b)}.
\end{equation}
For multilingual and code, we average the contrastive model with its KD starting point (\(\alpha = 0.2\)). For English, we average the stage-1 and stage-2 models (\(\alpha = 0.3\)). Averaging requires no extra training and consistently recovers geometry that later retrieval stages remove.

For \texttt{blink-multilingual-64M}, we found that contrastive training on bitext pulls translations together, which erases language identity and hurts language-identification tasks (\cref{sec:abl-contrastive}). To restore that signal without adding parameters, we assign each of 104 languages a fixed random unit vector \(\mathbf{c}_{l}\) and nudge each token toward the languages it appears in on NLLB text \citep{nllb2022}:
\begin{equation}
\mathbf{E}_{t} \leftarrow \mathbf{E}_{t} + \lambda \cdot \operatorname{median}_{t'}\left\| \mathbf{E}_{t'} \right\|\sum_{l}p(l \mid t)\mathbf{c}_{l},
\end{equation}
with \(\lambda = 0.05\). Because the offset is added directly to \(\mathbf{E}\), inference stays identical.

\section{Evaluation setup}\label{sec:eval}

We evaluate all models through MTEB \citep{muennighoff2023mteb, enevoldsen2025mmteb}. All models are evaluated at 256 dimensions, with float32 accumulation, L2-normalized outputs, and uncapped sequence length. Models with more dimensions are truncated to 256.

For each model, we develop on small dev sets to avoid overfitting to the final benchmarks (\cref{tab:evals}). If a model trains on benchmark training splits (such as CoIR or MIRACL), we also report held-out retrieval suites that share no training data with our corpora.

\begin{table}[t]
\centering
\footnotesize
\begin{tabularx}{\textwidth}{@{}l X X@{}}
\toprule
\textbf{Model} & \textbf{Final benchmarks} & \textbf{Dev sets} \\
\midrule
blink-8M & MTEB(eng, v2) (41 tasks); 12-task decontaminated BEIR \citep{thakur2021beir, sourty2026denseonlateon} (FEVER \citep{thorne2018fever} and Climate-FEVER \citep{diggelmann2020climatefever} excluded) & English dev (the classification, clustering, and STS tasks of MTEB(eng, v2)); NanoBEIR \citep{nanobeir}; cached BEIR \\
blink-multilingual-64M & MTEB(Multilingual, v2) (131 tasks); HAKARI MNanoBEIR, NanoBEIR-en, and NanoMIRACL \citep{hakari2026} & multilingual dev (60 MMTEB tasks); non-retrieval dev (19 MMTEB tasks); HAKARI \\
blink-code-16M & CoIR (10 tasks) \citep{li2024coir}; RTEB(Code) (6 public English tasks) \citep{rteb}; CodeEditSearch (13 languages) \citep{cassano2024codeeditsearch, muennighoff2024octopack} & code dev (all 10 CoIR tasks, at most 1,000 queries per subset, with a corpus of their relevant documents plus random others up to 20k); 10 held-out code retrieval tasks; semble semantic code search \citep{semble} \\
\bottomrule
\end{tabularx}
\caption{Final benchmarks and dev sets for each model.}
\label{tab:evals}
\end{table}

\section{Results}\label{sec:results}

We evaluate all three blink models against existing static embedding models at 256 dimensions. See \cref{app:details} for stage-by-stage tables and per-model training details.

\subsection{English: blink-8M}\label{sec:res-english}

\begin{table}[t]
\centering
\footnotesize
\setlength{\tabcolsep}{3.5pt}
\begin{tabular}{@{}lrrrrrrrrrrr@{}}
\toprule
\textbf{Model} & \textbf{Params} & \textbf{BEIR} & \textbf{Task} & \textbf{Type} & \textbf{Ret} & \textbf{Rerank} & \textbf{PairCls} & \textbf{Cls} & \textbf{Clust} & \textbf{STS} & \textbf{Summ} \\
\midrule
\rowcolor{oursbg}\textbf{blink-8M} & 7.7M & \textbf{46.72} & \textbf{55.34} & \textbf{52.24} & \textbf{38.86} & \textbf{43.11} & \textbf{78.42} & 67.88 & 41.43 & 73.56 & 22.44 \\
lattice-retrieval & 7.8M & 46.26 & 55.24 & 52.12 & 38.01 & 42.96 & 77.51 & 68.25 & \textbf{42.11} & 73.41 & 22.56 \\
bekko-static-v1 & 51.0M & 45.47 & 55.21 & 52.07 & 37.62 & 42.54 & 78.32 & 68.42 & 40.77 & \textbf{74.60} & 22.24 \\
\href{https://huggingface.co/minishlab/potion-base-32M}{potion-base-32M} & 16.2M & 40.35 & 54.02 & 51.58 & 31.94 & 42.52 & 77.33 & \textbf{70.48} & 41.49 & 73.17 & 24.14 \\
\href{https://huggingface.co/minishlab/potion-retrieval-32M}{potion-retrieval-32M} & 16.2M & 43.67 & 53.70 & 50.54 & 34.64 & 41.95 & 75.94 & 66.67 & 41.76 & 72.89 & 19.95 \\
\href{https://huggingface.co/minishlab/potion-base-8M}{potion-base-8M} & 7.6M & 39.96 & 53.30 & 51.07 & 31.22 & 41.79 & 76.62 & 70.41 & 39.88 & 72.45 & \textbf{25.14} \\
\href{https://huggingface.co/sentence-transformers/static-retrieval-mrl-en-v1}{static-ret-mrl-en-v1} & 7.8M & 42.14 & 52.00 & 49.08 & 33.87 & 41.57 & 74.68 & 63.16 & 39.98 & 71.35 & 18.95 \\
\bottomrule
\end{tabular}
\caption{MTEB(eng, v2) (41 tasks) and 12-task decontaminated BEIR \citep{sourty2026denseonlateon} (FEVER \citep{thorne2018fever} and Climate-FEVER \citep{diggelmann2020climatefever} excluded), all at 256 dimensions with normalized float32 embeddings. Parameter counts are at 256d.}
\label{tab:en-mteb}
\end{table}

\Cref{tab:en-mteb} reports full MTEB(eng, v2) \citep{enevoldsen2025mmteb} and 12-task decontaminated BEIR \citep{thakur2021beir, sourty2026denseonlateon} scores for \texttt{blink-8M} alongside \texttt{lattice-retrieval} \citep{lattice}, \texttt{bekko-static-embedding-v1} \citep{bekkostatic}, the \texttt{potion} models \citep{model2vec, tokenlearn}, and \texttt{static-retrieval-mrl-en-v1} \citep{aarsen2025static}, all run by us at 256 dimensions.

\texttt{blink-8M} achieves the highest task mean (55.34), type mean (52.24), and decontaminated BEIR score (46.72), leading on retrieval, reranking, and pair classification. Its stage-1 model (44.91 BEIR) beats \texttt{lattice-retrieval}'s stage-1 model (44.44 \citep{lattice}). Stage-2 hard-negative training adds +1.73 BEIR, but lowers the English dev score. Averaging stage 1 and stage 2, however, recovers most of that 0.86-point drop while keeping the BEIR gain (\cref{app:en-details}).

Even though \texttt{blink-8M} outperforms \texttt{potion-base} on average, the \texttt{potion} models remain 2.5 to 2.6 ahead on classification, concentrated in sentiment and toxicity tasks (ToxicConversations \citep{jigsaw2019toxicity}, TweetSentimentExtraction \citep{kaggle2020tweet}, IMDB \citep{maas2011imdb}) and StackExchange clustering \citep{geigle2021tweac}. Contrastive retrieval training appears to compress valence distinctions between topically similar sentences.

\subsection{Multilingual: blink-multilingual-64M}\label{sec:res-multilingual}

\begin{table}[t]
\centering
\footnotesize
\setlength{\tabcolsep}{3.5pt}
\begin{tabular}{@{}lrrrrrrrrrrr@{}}
\toprule
\textbf{Model} & \textbf{Task} & \textbf{Type} & \textbf{Bitext} & \textbf{Cls} & \textbf{Clust} & \textbf{InstRr} & \textbf{MLCls} & \textbf{PairCls} & \textbf{Rerank} & \textbf{Ret} & \textbf{STS} \\
\midrule
\rowcolor{oursbg}\textbf{blink-ml-64M} & \textbf{51.59} & \textbf{45.11} & \textbf{57.03} & 52.11 & 39.62 & $-$1.33 & \textbf{17.45} & \textbf{73.47} & \textbf{52.61} & 47.52 & \textbf{67.47} \\
bekko-static-v1 & 48.37 & 41.64 & 37.30 & 50.41 & \textbf{39.84} & $-$1.79 & 14.32 & 72.60 & 50.78 & \textbf{47.62} & 63.72 \\
\href{https://huggingface.co/minishlab/potion-multilingual-128M}{potion-ml-128M} & 47.67 & 40.59 & 40.72 & \textbf{52.34} & 37.88 & $-$1.65 & 15.15 & 71.38 & 47.08 & 41.22 & 61.15 \\
\href{https://huggingface.co/sentence-transformers/static-similarity-mrl-multilingual-v1}{static-sim-mrl-ml-v1} & 46.88 & 41.06 & 48.50 & 47.98 & 34.46 & \textbf{$-$0.86} & 14.29 & 73.16 & 48.83 & 39.49 & 63.67 \\
\midrule
\emph{bekko-static-v1 (1024d)} & \emph{50.18} & \emph{43.15} & \emph{43.68} & \emph{52.40} & \emph{40.03} & \emph{$-$1.65} & \emph{14.99} & \emph{72.81} & \emph{51.59} & \emph{49.96} & \emph{64.50} \\
\bottomrule
\end{tabular}
\caption{MTEB(Multilingual, v2) (131 tasks) at 256 dimensions. The bottom row is bekko's published 1024d leaderboard entry. Tasks per type: Bitext 13, Cls 43, Clust 16, InstRr 3, MLCls 5, PairCls 11, Rerank 6, Ret 18, STS 16.}
\label{tab:ml-mmteb}
\end{table}

\begin{table}[t]
\centering
\footnotesize
\begin{tabular}{@{}lrrr@{}}
\toprule
\textbf{Model (256d)} & \textbf{MNanoBEIR} & \textbf{NanoBEIR-en} & \textbf{NanoMIRACL} \\
\midrule
\rowcolor{oursbg}\textbf{blink-multilingual-64M} & \textbf{41.18} & 47.57 & 65.41 \\
bekko-static-embedding-v1 & 39.62 & \textbf{47.58} & \textbf{66.52} \\
potion-multilingual-128M & 31.83 & 36.67 & 47.77 \\
static-similarity-mrl-multilingual-v1 & 29.98 & 41.27 & 42.66 \\
\bottomrule
\end{tabular}
\caption{HAKARI retrieval (nDCG@10) \citep{hakari2026}. MNanoBEIR covers 14 languages; both blink and bekko train on MIRACL training splits.}
\label{tab:ml-hakari}
\end{table}

\Cref{tab:ml-mmteb} compares \texttt{blink-multilingual-64M} against \texttt{bekko-static-embedding-v1}, \texttt{potion-multilingual-128M}, and \texttt{static-similarity-mrl-multilingual-v1} on all 131 tasks of Multilingual MTEB \citep{enevoldsen2025mmteb}.

\texttt{blink-multilingual-64M} leads on task mean (51.59, +3.22 over \texttt{bekko-static-embedding-v1}), type mean (45.11, +3.47), and five of nine task types. The largest margins are on bitext mining (+8.5) and STS (+3.8). At 256 dimensions, it also beats \texttt{bekko-static-embedding-v1}'s published 1024-dimensional score by 1.41 points. \texttt{bekko-static-embedding-v1} stays slightly ahead on clustering (+0.22) and retrieval (+0.10), while \texttt{potion-multilingual-128M} still edges out classification (+0.23), mirroring the English pattern.

The gap widens outside English. Because 35 of MMTEB's 131 tasks are English-only, English carries heavy weight in the overall mean. On those 35 English tasks, \texttt{blink-multilingual-64M} and \texttt{bekko-static-embedding-v1} are tied (52.16 vs. 52.12). On the remaining 96 non-English tasks, \texttt{blink-multilingual-64M} leads by 4.0 points (51.38 vs. 47.39 for \texttt{potion-multilingual-128M} and 47.00 for \texttt{bekko-static-embedding-v1}). On HAKARI retrieval (\cref{tab:ml-hakari}), \texttt{blink-multilingual-64M} leads on 14-language MNanoBEIR (+1.56), ties on English NanoBEIR, and trails \texttt{bekko-static-embedding-v1} on NanoMIRACL ($-$1.11).

\subsection{Code: blink-code-16M}\label{sec:res-code}

\begin{table}[t]
\centering
\footnotesize
\begin{tabular}{@{}lrrrr@{}}
\toprule
\textbf{Model} & \textbf{CoIR (10)} & \textbf{RTEB(Code) (6)} & \textbf{CodeEditSearch (13)} & \textbf{semble} \\
\midrule
\rowcolor{oursbg}\textbf{blink-code-16M} & \textbf{46.82} & \textbf{34.67} & \textbf{49.58} & \textbf{0.652} \\
BM25 & 42.31 & 29.90 & 44.39 & -- \\
potion-code-16M-v2 & 40.67 & 29.21 & 46.50 & \textbf{0.652} \\
\href{https://huggingface.co/minishlab/potion-code-16M}{potion-code-16M} & 38.78 & 27.34 & 45.06 & -- \\
\bottomrule
\end{tabular}
\caption{Code retrieval summary (nDCG@10 for CoIR, RTEB(Code), and CodeEditSearch; MRR@10 for semble \citep{semble}). Full per-task and per-language tables are in \cref{app:code-tables}.}
\label{tab:code-summary}
\end{table}

\begin{figure}[t]
\centering
\begin{tikzpicture}
\begin{axis}[
  width=12cm, height=6cm,
  ymin=20, ymax=55, ytick={20,30,40,50},
  xmin=-0.3, xmax=6.3,
  xtick={0,...,6},
  xticklabels={Init, Tokenizer, KD, {CornStack\\triplets}, {CoIR\\pairs}, {Mined CoIR\\negatives}, Average},
  xticklabel style={align=center, font=\scriptsize},
  yticklabel style={font=\scriptsize, /pgf/number format/.cd, fixed, fixed zerofill, precision=1},
  ylabel={nDCG@10}, ylabel style={font=\scriptsize},
  ymajorgrids, grid style={gray!25, line width=0.3pt},
  axis x line*=bottom, axis y line*=left,
  every axis plot/.append style={line width=1pt, mark=*, mark size=1.6pt},
  clip=false,
]
\addplot[color=deepgreen] coordinates {(0,35.72) (1,39.82) (2,44.23) (3,49.81) (4,49.58) (5,49.20) (6,49.58)}
  node[right, font=\scriptsize\bfseries, pos=1] {CodeEditSearch};
\addplot[color=accent] coordinates {(0,32.61) (1,34.50) (2,40.03) (3,42.60) (4,45.92) (5,46.74) (6,46.82)}
  node[right, font=\scriptsize\bfseries, pos=1] {CoIR};
\addplot[color=rust] coordinates {(0,25.09) (1,23.82) (2,26.75) (3,33.41) (4,34.60) (5,34.88) (6,34.67)}
  node[right, font=\scriptsize\bfseries, pos=1] {RTEB(Code)};
\end{axis}
\end{tikzpicture}
\caption{Score progression of \texttt{blink-code-16M} across training stages, from the CodeRankEmbed lookup to the released model. Each stage adds one component to the previous one. The CornStack triplets already contain hard negatives, so the ``Mined CoIR negatives'' stage only shows the effect of replacing random negatives for the CoIR pairs with mined ones. It combines both mining rounds, which \cref{tab:code-ladder} lists separately.}
\label{fig:code-stages}
\end{figure}
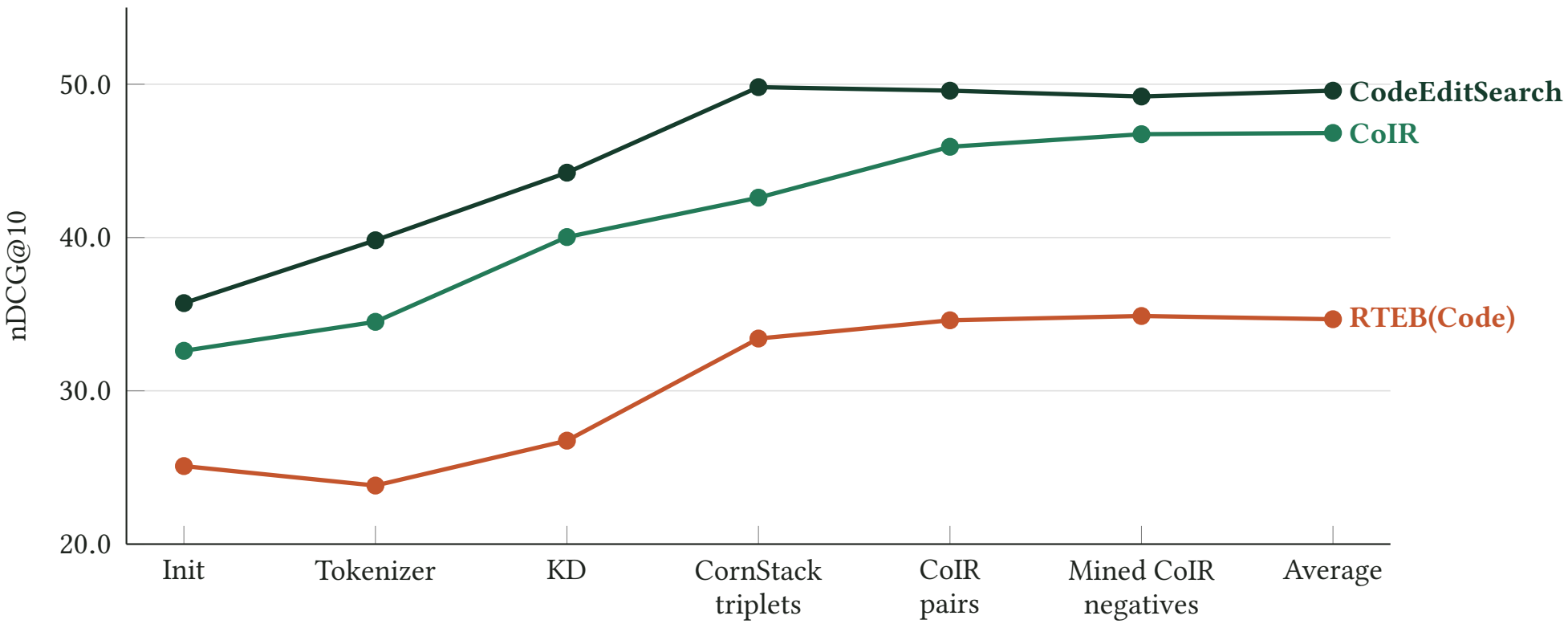

\texttt{blink-code-16M} replaces \texttt{potion-code-16M-v2} at the same 16M parameter count. \Cref{tab:code-summary} summarizes its performance across CoIR \citep{li2024coir}, RTEB(Code) \citep{rteb}, and CodeEditSearch \citep{cassano2024codeeditsearch, muennighoff2024octopack} (per-task and per-language breakdowns are in \cref{app:code-tables}).

On CoIR, \texttt{blink-code-16M} scores 46.82 (+6.15 over \texttt{potion-code-16M-v2} and +4.51 over BM25), winning 5 of 10 tasks. Because we train on the decontaminated CoIR training splits, CoIR itself is not zero-shot, but the gains transfer to unseen benchmarks. On RTEB(Code) (six public English tasks excluding Apps, which is in CoIR), \texttt{blink-code-16M} leads with 34.67 (+5.46 over \texttt{potion-code-16M-v2} and +4.77 over BM25). On CodeEditSearch, it beats \texttt{potion-code-16M-v2} on all 13 programming languages (+3.08 mean, with the largest gains on C++ +5.4, TypeScript +4.2, and C +4.0). On a separate 10-task held-out code suite, adding the CoIR training splits raised the score from 37.66 to 38.41 (before weight averaging), indicating transfer rather than overfitting to CoIR.

\Cref{fig:code-stages} shows how each stage of the recipe contributes to these scores. KD and contrastive training on CornStack, which already includes hard negatives, improve all three benchmarks. The other steps are more mixed: the custom tokenizer lowers RTEB(Code) by 1.27 at initialization, and CodeEditSearch peaks after contrastive training on CornStack, before any CoIR data is added. We did not have the compute to ablate the other two models as extensively; the stages we did evaluate for them are in \cref{app:details}.

The comparison with BM25 highlights where static embeddings help most in code search. BM25 outperforms static models if queries and code share exact identifiers or literals. However, when the query is a natural language description, \texttt{blink-code-16M} performs much better, because BM25 can no longer rely on lexical overlap between the description and the code.

\section{Analysis and ablations}\label{sec:ablations}

This section compares the various ablations and design decisions across the three models (\cref{tab:stages}). Supporting ablation tables are in \cref{app:ablations}.

\begin{table}[t]
\centering
\footnotesize
\begin{tabularx}{\textwidth}{@{}l X X X@{}}
\toprule
\textbf{Stage} & \textbf{English} & \textbf{Multilingual} & \textbf{Code} \\
\midrule
Own tokenizer & 5\(\times\) more tokenizer data: +0.0 MTEB, +0.8 NanoBEIR (noise) & vs. bge-m3 tokenizer (16M pairs): +0.7 MNanoBEIR, +2.1 NanoBEIR-en, +1.5 NanoMIRACL; 2\(\times\) faster & vs. CodeRankEmbed distill: +1.89 CoIR at init \\
Distillation & +9.0 dev, +3.8 NanoBEIR & vs. random start (16M pairs): +2.2 MNanoBEIR, +1.9 non-retrieval dev, +10.5 Tatoeba & +5.53 CoIR, +2.93 RTEB(Code) \\
Contrastive & +0.8 dev, +5.9 NanoBEIR (32M pairs) & +4.0 MNanoBEIR, +6.1 NanoBEIR-en, +8.6 NanoMIRACL, +12.1 Tatoeba (1M pairs) & +2.57 CoIR, +6.66 RTEB(Code) (CornStack) \\
Hard negatives & stage 2: +1.73 BEIR, $-$0.86 dev & bekko English-heavy set: $-$3.2 MNanoBEIR, $-$4.6 non-retrieval dev & CoIR pairs, teacher-mined: +0.27 CoIR; re-mined with own model: +0.55 CoIR \\
Weight average & +0.60 dev, +0.49 NanoBEIR, +0.08 BEIR & +0.09 full MMTEB & +0.08 CoIR, +0.38 CodeEditSearch, $-$0.21 RTEB(Code) \\
\bottomrule
\end{tabularx}
\caption{Effect of each recipe stage across the three domains. Dev refers to each domain's dev set (\cref{tab:evals}).}
\label{tab:stages}
\end{table}

\subsection{Tokenizer}

Training a greedy tokenizer on the target domain's data helped, especially when the domain drifted from the teacher's vocabulary. For code, replacing the vocabulary of a plain CodeRankEmbed distill with our domain-trained greedy tokenizer added +1.89 CoIR (32.61 to 34.50) and +4.10 CodeEditSearch at initialization, but cost 1.27 on RTEB(Code). In an earlier comparison against \texttt{potion-code-16M-v2}'s tokenizer, using a first version of our tokenizer trained on CornStack alone, the gap on the code dev set shrank from +10.5 at initialization to +4.0 after distillation and +1.0 after contrastive training. For multilingual, a greedy tokenizer trained on pairs plus C4 beat \texttt{bge-m3}'s Unigram tokenizer, whereas training the same greedy tokenizer on C4 alone lost 5 points on Tatoeba. This matches \texttt{bekko-static-embedding-v1}, where a custom tokenizer gained 3 to 4 points over mBERT and Gemma 2 vocabularies \citep{bekkostatic}. Contrastive training can repair most of a weak vocabulary, but not all of it.

We also tried the following tokenizer variations:

\begin{itemize}
\item
  \textbf{Casing:} uncased beat cased in all three domains.
\item
  \textbf{Corpus size:} 5\(\times\) more English tokenizer text improved compression by 0.2\% with no measurable score change.
\item
  \textbf{Code-specific rules:} splitting \texttt{camelCase} and \texttt{snake\_case} identifiers tied plain greedy tokenization on CoIR.
\item
  \textbf{Vocabulary size:} while increasing vocabulary size helped, it was not worth the investment in terms of model size.
\end{itemize}

\subsection{Distillation and initialization}

Initializing from a teacher lookup and running knowledge distillation helped everywhere. For English, KD improved the English dev set by +9 points and NanoBEIR by +4 points; for code, it added +5 points on CoIR before any contrastive step.

To test whether random initialization catches up as contrastive data scales, we compared both starting points on multilingual pairs (\cref{tab:ml-distilled}). At small scale, the retrieval gap narrowed quickly (from +5.0 MNanoBEIR at 1M pairs to +1.9 at 4M), suggesting that random initialization might catch up with more data. At 16M pairs, however, the distilled start stayed ahead on every metric (+2.2 MNanoBEIR, +1.9 non-retrieval dev, and +10.5 Tatoeba \citep{artetxe2019tatoeba}). Our hypothesis is that the cross-lingual geometry that \texttt{bge-m3} provides is hard to recover from pairs alone. Token-lookup initialization itself also mattered: starting KD from teacher-embedded tokens instead of random SIF-weighted vectors added +2.6 MNanoBEIR, +3.7 NanoBEIR-en, and +2.4 NanoMIRACL after contrastive training.

For multilingual, we chose \texttt{bge-m3} with mean pooling as the teacher because its token lookup gave the best starting point of the teachers we compared (\cref{tab:ml-teachers}).

Scaling KD data itself hits diminishing returns quickly. Moving from 1M to 10M C4 texts for English changed nothing measurable; doubling multilingual KD data from 250k to 4M texts gained only about 0.1 per doubling on the multilingual dev set (\cref{fig:ml-scaling}, left). Once the student captures the teacher's rough geometry, extra compute is far better spent on contrastive training.

\subsection{Contrastive training}\label{sec:abl-contrastive}

\begin{figure}[t]
\centering
\pgfplotsset{scalingplot/.style={
  width=6.5cm, height=4.5cm,
  ymin=51.6, ymax=52.8, ytick={51.6,52.0,52.4,52.8},
  ylabel={dev}, ylabel style={font=\scriptsize},
  ticklabel style={font=\scriptsize},
  yticklabel style={/pgf/number format/.cd, fixed, fixed zerofill, precision=1},
  xlabel style={font=\scriptsize}, title style={font=\footnotesize\bfseries},
  ymajorgrids, grid style={gray!25, line width=0.3pt},
  axis x line*=bottom, axis y line*=left,
  enlarge x limits=0.08,
}}
\begin{tikzpicture}
\begin{axis}[scalingplot, title={KD texts}, xlabel={texts (4M pairs after)},
  xtick={0,...,4}, xticklabels={250k, 500k, 1M, 2M, 4M}]
\addplot[color=accent, line width=1pt, mark=*, mark size=1.6pt] coordinates {(0,51.82) (1,51.79) (2,51.89) (3,52.03) (4,52.12)};
\end{axis}
\end{tikzpicture}\hfill
\begin{tikzpicture}
\begin{axis}[scalingplot, title={Contrastive pairs}, xlabel={pairs (2M KD start)},
  xtick={0,...,2}, xticklabels={4M, 8M, 16M}]
\addplot[color=accent, line width=1pt, mark=*, mark size=1.6pt] coordinates {(0,52.03) (1,52.55) (2,52.70)};
\end{axis}
\end{tikzpicture}
\caption{Scaling on the multilingual dev set. Left: doubling KD texts adds about 0.1 per doubling. Right: scaling contrastive pairs yields larger gains.}
\label{fig:ml-scaling}
\end{figure}
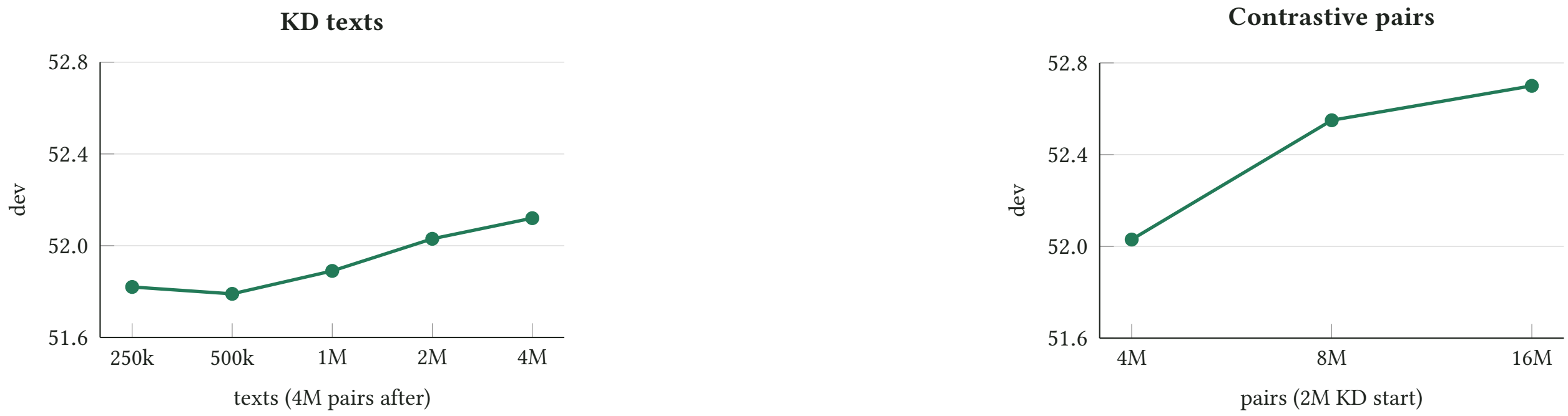

As expected, contrastive training is the main source of retrieval gains in all three domains (+5.9 NanoBEIR in English, +4 to +9 across multilingual retrieval and +12 on Tatoeba, +6.7 on RTEB(Code)). We again see diminishing returns: tripling English pairs from 32M to 96M added +0.5 English dev and +0.3 NanoBEIR, and doubling multilingual pairs from 4M to 16M raised multilingual dev from 52.03 to 52.55 to 52.70 (\cref{fig:ml-scaling}, right).

Data composition mattered more than raw volume. In multilingual training, increasing the English share from 0\% to 50\% improved English retrieval (+2.8 NanoBEIR-en) against cross-lingual quality ($-$6.0 Tatoeba) almost linearly, with roughly 11\% English giving the best overall balance (\cref{tab:ml-english}). In code, adding more CornStack pairs to the CoIR mix lowered CoIR by 0.9 to 1.5 points by diluting the CoIR share, while lifting held-out code retrieval by 0.3 to 0.6 points (\cref{tab:code-mix}).

Contrastive training also has predictable side effects on specific tasks. In English, it drops sentiment and toxicity classification by 4 to 11 points compared to KD-only \texttt{potion-base} models. In multilingual, bitext training steadily erases language identity: the mean of the three language-identification tasks (Indic \citep{madhani2023indiclid}, Cyrillic-Turkic \citep{goldhahn2012leipzig}, Nordic \citep{haas2021nordic}) drops from 56.0 at 4M pairs to 44.4 at 16M. Post-hoc language codes recover most of that loss on \texttt{IndicLangClassification} (26.3 to 64.9) at a cost of 0.07 across the other 128 MMTEB tasks, adding +0.28 overall.

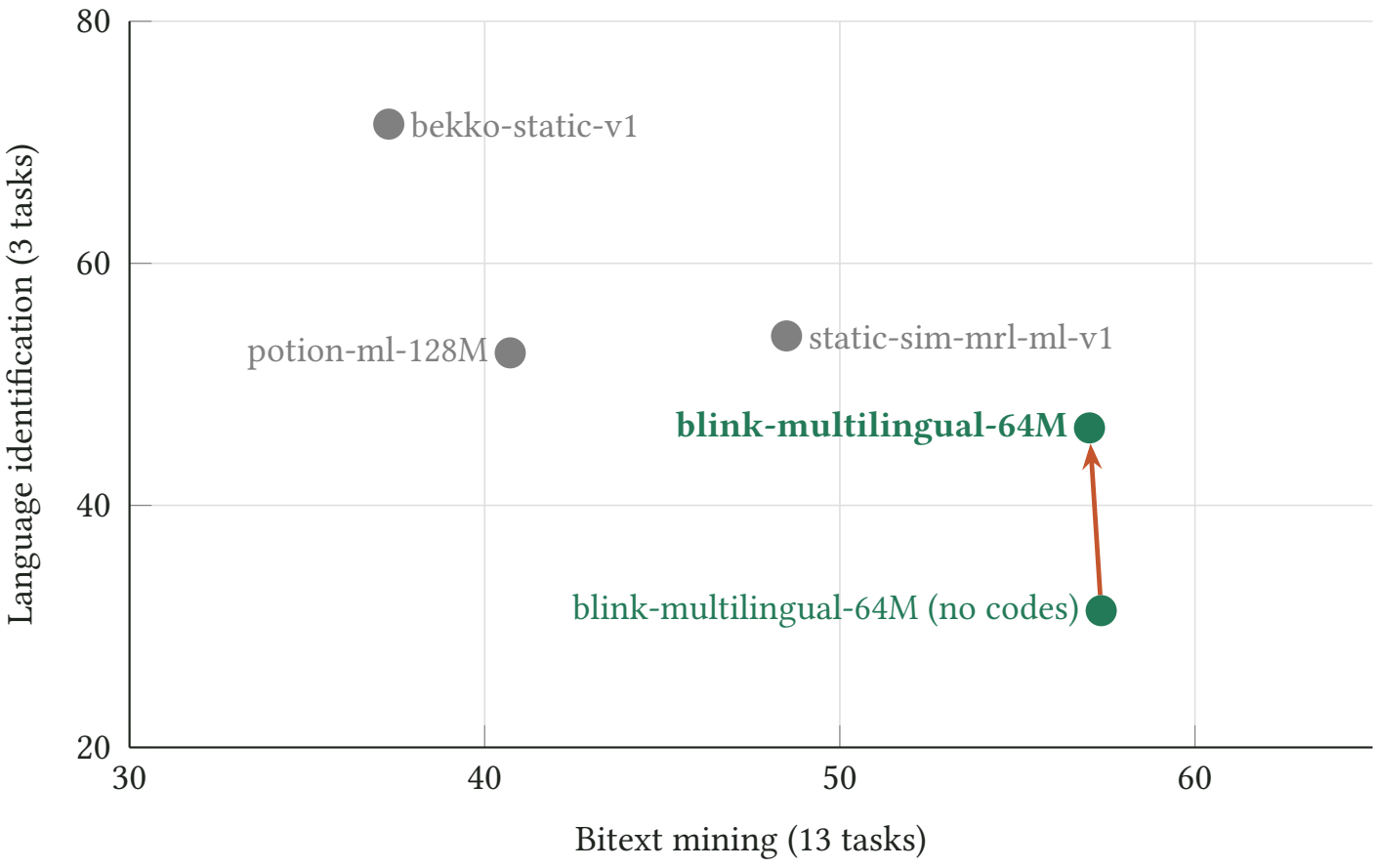
\begin{figure}[t]
\centering
\begin{tikzpicture}
\begin{axis}[
  width=10cm, height=6.5cm,
  xmin=30, xmax=65, ymin=20, ymax=80,
  xtick={30,40,50,60}, ytick={20,40,60,80},
  xlabel={Bitext mining (13 tasks)}, ylabel={Language identification (3 tasks)},
  label style={font=\scriptsize}, ticklabel style={font=\scriptsize},
  grid=major, grid style={gray!25, line width=0.3pt},
  axis x line*=bottom, axis y line*=left,
  clip=false,
  nodes near coords, point meta=explicit symbolic,
  every node near coord/.append style={font=\scriptsize, inner sep=4pt},
]
\draw[-{Stealth[length=5pt]}, rust, line width=0.9pt, shorten <=3pt, shorten >=3pt] (axis cs:57.36,31.3) -- (axis cs:57.03,46.4);
\addplot[only marks, mark=*, mark size=2.8pt, color=gray, nodes near coords align={right}] coordinates {
  (37.30,71.5) [bekko-static-v1]
  (48.50,54.0) [static-sim-mrl-ml-v1]
};
\addplot[only marks, mark=*, mark size=2.8pt, color=gray, nodes near coords align={left}] coordinates {
  (40.72,52.6) [potion-ml-128M]
};
\addplot[only marks, mark=*, mark size=2.8pt, color=accent, nodes near coords align={left}] coordinates {
  (57.36,31.3) [blink-multilingual-64M (no codes)]
  (57.03,46.4) [\textbf{blink-multilingual-64M}]
};
\end{axis}
\end{tikzpicture}
\caption{Bitext mining against language identification on MMTEB, at 256 dimensions. The arrow shows the effect of adding language codes.}
\label{fig:bitext-lid}
\end{figure}

This reflects a tension that is hard to avoid in a static model (\cref{fig:bitext-lid}). Bitext mining needs a word and its translation to have the same vector, while language identification needs their vectors to differ. The language codes partly resolve this: they raise the language-identification mean from 31.3 to 46.4 and lower bitext mining by only 0.3. \texttt{bekko-static-embedding-v1} sits at the other end, with the best language identification but the weakest cross-lingual transfer.

\subsection{Hard negatives}\label{sec:abl-negatives}

Hard negatives helped only when they matched both the target distribution and the model family:

\begin{itemize}
\item
  \textbf{English:} a second stage on 1.57M English queries with 10 negatives each added +1.73 BEIR (\cref{tab:en-stage2}).
\item
  \textbf{Multilingual:} fine-tuning on bekko's English-heavy hard-negative set lowered performance on every metric ($-$3.2 MNanoBEIR, $-$4.6 non-retrieval dev). It especially lowered performance on bitext mining (42.7 to 26.1).
\item
  \textbf{Code:} self-mined negatives beat transformer-mined negatives. Mining CoIR negatives with our own development model gained +0.55 CoIR over mining with \texttt{CodeRankEmbed} (\cref{tab:code-miners}). To test whether false negatives were the cause, we used positive-aware margin filtering (0.95 down to 0.80, following NV-Retriever \citep{moreira2024nvretriever}), which did not change performance. A static model makes different mistakes than a transformer, so a static miner surfaces negatives that are actually hard for a static encoder.
\end{itemize}

\subsection{Weight averaging and negative results}

Element-wise averaging with an earlier stage was neutral to positive in every project and costs no compute. In English, 30/70 averaging of stage 1 and stage 2 recovered most of the MTEB performance lost during contrastive training while also improving BEIR. In multilingual and code, 20/80 averaging with the KD checkpoint raises performance overall.

\section{Conclusion}

We presented \emph{blink}, a recipe for training static embedding models that combines a domain-trained greedy tokenizer, teacher-lookup initialization with SIF weights, Knowledge distillation, contrastive training with domain-matched hard negatives, and checkpoint weight averaging. Applied across English, 100+ languages, and code, the recipe produces models that outperform existing 256-dimensional static embeddings on MTEB(eng, v2), MMTEB, CoIR, and RTEB(Code).

Across all three domains, we converged on a consistent recipe: training an uncased greedy tokenizer on domain data rather than reusing a generic vocabulary; initializing from a distilled teacher rather than random vectors; balancing the contrastive data mix rather than only scaling pair count; matching hard negatives to both the target domain and the static model family; and averaging the final checkpoint with an earlier stage to recover geometry lost during retrieval training.

All three models (\texttt{minishlab/\allowbreak blink-8M}, \texttt{minishlab/\allowbreak blink-multilingual-64M}, \texttt{minishlab/\allowbreak blink-code-16M}) are available on Hugging Face.

\bibliographystyle{ACM-Reference-Format}
\bibliography{refs}

\clearpage
\appendix
\section{Per-model training details}\label{app:details}

This appendix collects the exact data construction, decontamination, and stage-by-stage progression for each of the three models.

\subsection{blink-8M (English)}\label{app:en-details}

\textbf{Data.} Stage 1 samples 96M pairs from LightOn's \href{https://huggingface.co/datasets/lightonai/embeddings-pre-training-curated}{curated English pre-training pairs} \citep{lighton, sourty2026denseonlateon, zhang2024mgte} (33 corpora, rule-filtered, deduplicated, and reranker-filtered), sampling corpus \(c\) in proportion to \(n_{c}^{0.5}\) and truncating texts at 2,000 characters. The 30,000-token uncased greedy tokenizer is trained on a 32M-pair sample drawn the same way (capped at 1M rows per corpus). KD trains on \href{https://huggingface.co/datasets/minishlab/tokenlearn-c4-en-bge-base-en-v1.5}{1.1M C4 texts} \citep{raffel2019t5} with precomputed \texttt{bge-base-en-v1.5} embeddings until convergence. Stage 1 runs 3 epochs (46,882 steps per epoch, reshuffled each epoch) at batch size 2048, constant lr 0.2, and \(\tau = 0.03\). Stage 2 runs 3 epochs at lr 0.2 on LightOn's \href{https://huggingface.co/datasets/lightonai/embeddings-fine-tuning-filtered-en}{filtered English fine-tuning set} \citep{sourty2026denseonlateonfullyopen} (1.57M queries from FiQA \citep{maia2018fiqa}, NQ \citep{kwiatkowski2019nq}, HotpotQA \citep{yang2018hotpotqa}, MS MARCO \citep{bajaj2016msmarco}, FEVER \citep{thorne2018fever}, SQuAD v2 \citep{rajpurkar2018squad2}, TriviaQA \citep{joshi2017triviaqa}, MIRACL \citep{zhang2023miracl}, and MLDR \citep{chen2024bgem3}, each with 10 NV-Retriever-mined negatives \citep{moreira2024nvretriever}). The released model averages 30\% stage 1 (epoch 3) and 70\% stage 2.

\begin{table}[H]
\centering
\footnotesize
\begin{tabular}{@{}lrrr@{}}
\toprule
\textbf{Stage} & \textbf{Dev} & \textbf{NanoBEIR} & \textbf{BEIR} \\
\midrule
Tokenizer, bge-base-en-v1.5 lookup, PCA, SIF & 51.41 & 40.76 & -- \\
+ KD (bge-base-en-v1.5, 1.1M C4) & 60.40 & 44.52 & -- \\
+ stage 1, 32M pairs, 1 epoch & 61.23 & 50.41 & 44.86 \\
+ stage 1, 96M pairs, 1 epoch & 61.74 & 50.67 & 44.45 \\
+ stage 1, 96M pairs, 3 epochs & 61.75 & 51.43 & 44.91 \\
+ stage 2 (hard negatives) & 60.89 & 51.31 & 46.64 \\
\rowcolor{oursbg}+ average, 0.3 stage 1 + 0.7 stage 2 (released) & 61.49 & 51.80 & 46.72 \\
\bottomrule
\end{tabular}
\caption{blink-8M stage-by-stage progression at 256 dimensions. Dev is the English dev set, the task mean over the classification, clustering, and STS tasks of MTEB(eng, v2); BEIR is the 12-task decontaminated BEIR mean.}
\label{tab:en-ladder}
\end{table}

\subsection{blink-multilingual-64M}\label{app:ml-details}

\textbf{Tokenizer v2.} Our initial greedy tokenizer trained on multilingual contrastive pairs and multilingual C4 \citep{xue2021mt5} already beat \texttt{bge-m3}'s Unigram tokenizer, but produced high \texttt{{[}UNK{]}} rates on unspaced scripts (10\% of Thai and 23\% of Lao on Flores \citep{goyal2022flores, nllb2022}) because Hugging Face's greedy tokenizer maps any pretoken over 100 characters to \texttt{{[}UNK{]}}. Switching to byte-level tokenization hurt scores. We instead built tokenizer v2 with four additions: (1) topping up scripts below 0.5\% of the corpus with C4 text, (2) adding word-initial and \texttt{\#\#} single-character tokens for every letter and mark across all 57 covered scripts (minimum 30 tokens), (3) chunking pretokens every 100 characters before tokenization, and (4) adding 20k jieba-segmented Chinese words \citep{sun2012jieba} and 10k Sudachi-segmented Japanese words \citep{takaoka2018sudachi}. Tokenizer v2 eliminates \texttt{{[}UNK{]}} on Flores, compresses Burmese, Khmer, and Chinese to 0.95\(\times\), 0.84\(\times\), and 0.89\(\times\) \texttt{bge-m3}'s token counts, and improves low-resource languages (Sinhala +2.2, Punjabi +1.7, Gujarati +1.6) while tying overall on the multilingual dev set (51.79 vs. 51.69 and 51.74 for two v1 seeds).

\textbf{Training data.} KD runs on \href{https://huggingface.co/datasets/minishlab/tokenlearn-c4-multilingual-bge-m3}{4.2M multilingual C4 texts} with precomputed \texttt{bge-m3} embeddings. Contrastive training runs for 2 epochs over 64M pairs (batch 4096, lr 0.05 with 10\% warmup and cosine decay, \(\tau = 0.05\)) sampled at temperature \(\alpha = 0.5\) from bekko's \href{https://huggingface.co/datasets/hotchpotch/bekko-embedding-v1-unsupervised}{unsupervised pair collection} \citep{bekko2026}: mMARCO \citep{bonifacio2021mmarco}, MIRACL \citep{zhang2023miracl}, Wikipedia IR, SWIM-IR \citep{thakur2024swimir}, NLI \citep{bowman2015snli, williams2018mnli}, FineWeb2-IR \citep{penedo2025fineweb2}, CC-News \citep{hamborg2017newsplease}, OPUS-100 \citep{zhang2020opus100}, WikiMatrix \citep{schwenk2021wikimatrix}, NLLB bitext \citep{nllb2022, schwenk2021ccmatrix, heffernan2022bitext}, and English pairs. We add NLLB English bitext for nine under-represented languages (Amharic, Assamese, Faroese, Sorani, Kurmanji, Tswana, Zulu, Swati, and Minangkabau), filtering out religious sources because BibleNLP \citep{akerman2023ebible} is in MMTEB.

\textbf{Progression.} \Cref{tab:ml-ladder} tracks full MMTEB from our initial run (tokenizer v1, 2M KD, 57M pairs, 1 epoch) to the released single-run recipe. An earlier two-run average combining that initial run with a broader 64M-pair run gained +1.85 points (mostly bitext mining); switching to a single 2-epoch run on the broader data with tokenizer v2 and 4M KD matched the two-run average (51.23 vs. 51.16). Averaging with a 16M-pair non-bitext run plus language codes tied the release on task mean (51.60) and won 8 of 9 task types against other 256d models, but had a lower type mean (44.69 vs. 45.11) and required two contrastive runs, so we released the simpler single-run model.

\begin{table}[H]
\centering
\footnotesize
\begin{tabular}{@{}lrr@{}}
\toprule
\textbf{Model} & \textbf{Mean (task)} & \textbf{Mean (type)} \\
\midrule
bekko-static-embedding-v1 (256d baseline) & 48.37 & 41.64 \\
Initial run: tokenizer v1, 2M KD, 57M pairs, 1 epoch & 49.31 & 42.64 \\
50/50 average of initial run + 64M-pair broad run & 51.16 & 44.48 \\
Single run: tokenizer v2, 4M KD, 64M pairs \(\times\) 2 + NLLB & 51.23 & 45.06 \\
+ 0.2 KD weight average & 51.32 & \textbf{45.11} \\
+ 50/50 average with 16M-pair non-bitext run & 51.43 & 44.82 \\
+ non-bitext average + language codes (\(\lambda = 0.1\)) & \textbf{51.60} & 44.69 \\
\rowcolor{oursbg}Single run + 0.2 KD average + language codes (\(\lambda = 0.05\), released) & \textbf{51.60} & \textbf{45.11} \\
\bottomrule
\end{tabular}
\caption{Full MMTEB (131 tasks, 256 dimensions) progression for blink-multilingual-64M. (The released model rounds to 51.59 in the final rerun in \cref{tab:ml-mmteb}.)}
\label{tab:ml-ladder}
\end{table}

\subsection{blink-code-16M}\label{app:code-details}

\textbf{Tokenizer and data.} The 62,500-token uncased greedy tokenizer is trained on 1.2M CornStack queries and documents (Go, Java, JavaScript, PHP, Python, Ruby) plus 4.1M texts from the CoIR training splits. KD runs on 1.2M CornStack texts using \texttt{CodeRankEmbed}. Contrastive training runs for 3 epochs over 4.5M triplets (batch 4096, lr 0.05 with cosine decay and 10\% warmup, \(\tau = 0.05\), one hard negative per pair) combining:

\begin{itemize}
\item
  \href{https://huggingface.co/datasets/minishlab/coir-train-hard-negatives}{\textbf{CoIR train hard negatives}} (2.09M triplets across 9 CoIR train splits), mined in two rounds: first with \texttt{CodeRankEmbed}, then re-mined with the static model trained on those negatives.
\item
  \href{https://huggingface.co/datasets/minishlab/cornstack-hard-negatives}{\textbf{CornStack hard negatives}} (2.4M triplets, 400k per language), selecting the highest-scoring of CornStack's own negatives that still scores below the positive (23\% to 50\% of pairs have no qualifying negative and are skipped to avoid false negatives).
\end{itemize}

\textbf{Decontamination.} CoIR's train and test splits overlap substantially: 76\% of CosQA's \citep{huang2021cosqa} relevant test documents also appear as train positives, as do 20\% of CodeFeedbackMT's and 9\% of CodeFeedbackST's \citep{zheng2024opencodeinterpreter}. Matching after whitespace normalization, we remove every triplet whose query is a test query or whose positive/negative is a relevant test document (19,073 of 2.11M CoIR triplets, or 0.9\%, plus 6 CornStack triplets). This costs 0.28 CoIR, concentrated in CosQA.

\begin{table}[H]
\centering
\footnotesize
\begin{tabular}{@{}lrrrr@{}}
\toprule
\textbf{Step} & \textbf{CoIR} & \textbf{RTEB(Code)} & \textbf{CodeEditSearch} & \textbf{semble} \\
\midrule
1. CodeRankEmbed lookup (teacher vocabulary) & 32.61 & 25.09 & 35.72 & 0.559 \\
2. + custom code tokenizer & 34.50 & 23.82 & 39.82 & 0.609 \\
3. + KD (1.2M CornStack) & 40.03 & 26.75 & 44.23 & 0.638 \\
4. + contrastive training on CornStack & 42.60 & 33.41 & \textbf{49.81} & \textbf{0.653} \\
5. + CoIR train pairs & 45.92 & 34.60 & 49.58 & 0.642 \\
6. + hard negatives mined by CodeRankEmbed & 46.19 & 34.42 & 49.20 & 0.644 \\
7. + hard negatives re-mined by step-6 static model & 46.74 & \textbf{34.88} & 49.20 & 0.643 \\
\rowcolor{oursbg}8. + 0.2 KD weight average (released) & \textbf{46.82} & 34.67 & 49.58 & 0.652 \\
\bottomrule
\end{tabular}
\caption{blink-code-16M stage-by-stage progression; each row adds one component to the row above.}
\label{tab:code-ladder}
\end{table}

\section{Detailed ablation tables}\label{app:ablations}

\subsection{English stage-2 variants}

\begin{table}[H]
\centering
\footnotesize
\begin{tabular}{@{}lrrrrr@{}}
\toprule
\textbf{Stage-2 variant} & \textbf{Dev} & \textbf{Cls} & \textbf{Clust} & \textbf{STS} & \textbf{BEIR} \\
\midrule
lr 0.2 constant, 10 negatives (used) & 60.89 & 67.26 & 40.69 & 73.17 & \textbf{46.64} \\
+ KL loss on cross-encoder scores & 60.90 & -- & -- & -- & \textbf{46.64} \\
lr 0.2 with linear decay & 61.10 & -- & -- & -- & 46.53 \\
lr 0.05 constant, 10 epochs & 60.98 & -- & -- & -- & 46.49 \\
3 hard negatives instead of 10 & 61.02 & 67.33 & 40.84 & 73.36 & 46.18 \\
20\% pre-training pairs mixed in & \textbf{61.26} & 67.64 & 41.34 & 73.30 & 46.27 \\
\midrule
Average: 0.2 stage 1 + 0.8 stage 2 & 61.32 & 67.70 & 41.30 & 73.44 & 46.80 \\
\rowcolor{oursbg}Average: 0.3 stage 1 + 0.7 stage 2 (released) & \textbf{61.49} & 67.88 & 41.53 & 73.56 & 46.72 \\
Average: 0.2 stage 1 + 0.6 stage 2 + 0.2 KD & 61.44 & 67.82 & 41.47 & 73.51 & 46.89 \\
\bottomrule
\end{tabular}
\caption{English stage-2 fine-tuning variants and weight averages, all starting from the 3-epoch stage-1 checkpoint.}
\label{tab:en-stage2}
\end{table}

\subsection{Multilingual teachers, initialization, temperature, and English share}

\begin{table}[H]
\centering
\footnotesize
\begin{tabular}{@{}lrrrrr@{}}
\toprule
\textbf{Teacher, pooling} & \textbf{STS17} & \textbf{STS22} & \textbf{SIB200} & \textbf{Tatoeba} & \textbf{NanoBEIR-en} \\
\midrule
\rowcolor{oursbg}\textbf{bge-m3, mean} & \textbf{53.4} & \textbf{48.6} & 5.9 & \textbf{26.1} & \textbf{36.1} \\
bge-m3, CLS & 49.0 & 48.2 & 5.8 & 22.9 & 32.9 \\
\href{https://huggingface.co/Alibaba-NLP/gte-multilingual-base}{gte-multilingual-base}, CLS & 46.3 & 45.5 & \textbf{7.3} & 21.3 & 29.9 \\
gte-multilingual-base, mean & 43.2 & 44.7 & 7.1 & 20.7 & 27.5 \\
\href{https://huggingface.co/hotchpotch/bekko-embedding-v1-a8m}{bekko-embedding-v1-a8m}, mean & 43.2 & 45.1 & 4.3 & 14.1 & 27.7 \\
\href{https://huggingface.co/intfloat/multilingual-e5-large-instruct}{multilingual-e5-large-instruct}, mean & 41.4 & 36.1 & 5.5 & 7.7 & 24.6 \\
\href{https://huggingface.co/intfloat/multilingual-e5-base}{multilingual-e5-base}, mean & 39.2 & 38.1 & 5.1 & 14.8 & 29.0 \\
\href{https://huggingface.co/Qwen/Qwen3-Embedding-0.6B}{Qwen3-Embedding-0.6B}, mean or last & 16.2 & 23.5 & 3.2 & 0.2 & 4.3 \\
\bottomrule
\end{tabular}
\caption{Multilingual teacher comparison at token-lookup initialization (PCA to 256d, no KD or contrastive training). Tasks: STS17 \citep{cer2017semeval}, STS22 \citep{chen2022semeval}, SIB200 \citep{adelani2024sib200}, Tatoeba \citep{artetxe2019tatoeba}.}
\label{tab:ml-teachers}
\end{table}

\begin{table}[H]
\centering
\footnotesize
\begin{tabular}{@{}lrrrr@{}}
\toprule
\textbf{Initialization, budget} & \textbf{MNanoBEIR} & \textbf{NanoBEIR-en} & \textbf{NanoMIRACL} & \textbf{Tatoeba} \\
\midrule
Random, 1M pairs & 31.6 & 39.5 & 51.9 & -- \\
Distilled, 1M pairs & 36.6 & 43.6 & 58.0 & 39.9 \\
Random, 4M pairs & 35.1 & 43.1 & 59.4 & 27.5 \\
Distilled, 4M pairs & 37.0 & 44.7 & 60.9 & about 40 \\
\midrule
Random, 16M pairs & 36.31 & 45.44 & 61.80 & 30.7 \\
\rowcolor{oursbg}Distilled, 16M pairs & \textbf{38.46} & \textbf{45.72} & \textbf{63.32} & \textbf{41.2} \\
\bottomrule
\end{tabular}
\caption{Distilled (\protect\texttt{bge-m3} lookup + KD) vs. random initialization on multilingual pairs. Random runs use lr 0.25 and \(\tau = 0.03\); distilled runs use lr 0.05, with \(\tau = 0.03\) at 1M pairs and \(\tau = 0.05\) at 16M. At 16M pairs, non-retrieval dev is 53.21 vs. 51.28.}
\label{tab:ml-distilled}
\end{table}

\begin{table}[H]
\centering
\footnotesize
\begin{tabular}{@{}lrrrrr@{}}
\toprule
\textbf{\(\tau\) (scale)} & \textbf{MNanoBEIR} & \textbf{NanoBEIR-en} & \textbf{NanoMIRACL} & \textbf{STS17} & \textbf{Tatoeba} \\
\midrule
0.02 (50) & 36.1 & 43.0 & 57.6 & 59.4 & 38.3 \\
0.03 (33, bekko) & 36.6 & 43.6 & 58.0 & 61.9 & 39.9 \\
\rowcolor{oursbg}\textbf{0.05 (20)} & \textbf{37.6} & \textbf{44.1} & \textbf{58.8} & 64.2 & 42.2 \\
0.07 (14) & 37.2 & 42.1 & 58.2 & \textbf{64.4} & \textbf{43.3} \\
\bottomrule
\end{tabular}
\caption{InfoNCE temperature sweep from a distilled multilingual start (1M pairs).}
\label{tab:ml-temp}
\end{table}

\begin{table}[H]
\centering
\footnotesize
\begin{tabular}{@{}lrrrrr@{}}
\toprule
\textbf{English / source} & \textbf{Share} & \textbf{NanoBEIR-en} & \textbf{MNanoBEIR} & \textbf{Tatoeba} & \textbf{Dev (non-ret.)} \\
\midrule
0 & 0\% & 44.1 & 37.6 & \textbf{42.2} & 52.2 \\
\rowcolor{oursbg}5k & 11\% & 45.0 & 37.6 & 40.6 & \textbf{52.5} \\
15k & 28\% & 45.4 & 37.6 & 38.8 & 52.3 \\
40k & 50\% & \textbf{46.9} & 37.7 & 36.2 & 51.9 \\
\bottomrule
\end{tabular}
\caption{Effect of English pair share on English retrieval vs. cross-lingual quality (1M multilingual pairs + English).}
\label{tab:ml-english}
\end{table}

\subsection{Code data mix, negative miners, and vocabulary size}

\begin{table}[H]
\centering
\footnotesize
\begin{tabular}{@{}lrrr@{}}
\toprule
\textbf{Data mix} & \textbf{CoIR} & \textbf{Held-out (10)} & \textbf{semble} \\
\midrule
potion-code-16M-v2 (baseline) & 40.67 & 33.58 & \textbf{0.652} \\
1.2M CornStack HN + CoIR pairs & 46.27 & 37.13 & 0.644 \\
3.4M CornStack HN + CoIR pairs & 45.39 & \textbf{37.77} & 0.647 \\
1.2M CornStack HN + mined CoIR HN & \textbf{47.03} & 37.16 & 0.644 \\
3.4M CornStack HN + mined CoIR HN & 46.30 & 37.72 & 0.649 \\
50/50 average of the two runs above (+ 0.2 KD) & 46.68 & 37.60 & 0.650 \\
\bottomrule
\end{tabular}
\caption{Code data mix trade-off between CoIR and 10 held-out code retrieval tasks (earlier exact-match decontamination; seed noise on CoIR is about 0.04). The released single run (2.4M CornStack HN + CoIR HN) matches the two-run average within 0.1 on every benchmark.}
\label{tab:code-mix}
\end{table}

\begin{table}[H]
\centering
\footnotesize
\begin{tabular}{@{}lrrrr@{}}
\toprule
\textbf{Miner for CoIR hard negatives} & \textbf{Hard found} & \textbf{CoIR} & \textbf{RTEB(Code)} & \textbf{CodeEditSearch} \\
\midrule
Earlier static model (1.2M CornStack + CoIR) & 79\% & \textbf{46.90} & 34.48 & 49.50 \\
CodeRankEmbed (no margin) & 88\% & 46.34 & 34.16 & 49.60 \\
CodeRankEmbed, margin 0.95 & -- & 46.26 & 34.18 & 49.77 \\
CodeRankEmbed, margin 0.90 & -- & 46.41 & 34.43 & 49.73 \\
CodeRankEmbed, margin 0.85 & -- & 46.28 & 34.49 & \textbf{49.95} \\
CodeRankEmbed, margin 0.80 & -- & 46.16 & 34.48 & 49.78 \\
potion-code-16M-v2 & 60\% & 46.30 & 34.45 & 49.79 \\
\rowcolor{oursbg}Two rounds: CodeRankEmbed, then static model (released) & 78\% & 46.82 & \textbf{34.67} & 49.58 \\
\bottomrule
\end{tabular}
\caption{Comparison of hard-negative miners for the CoIR training pairs. ``Hard found'' is the fraction of pairs that find a qualifying negative below the positive's score (others fall back to a random document).}
\label{tab:code-miners}
\end{table}

\begin{table}[H]
\centering
\footnotesize
\begin{tabular}{@{}lrrrr@{}}
\toprule
\textbf{Vocabulary} & \textbf{Params} & \textbf{CoIR} & \textbf{RTEB(Code)} & \textbf{CodeEditSearch} \\
\midrule
30,000 (CornStack) & 7.7M & 46.17 & 34.24 & 49.09 \\
62,500 (CornStack) & 16.0M & 46.73 & 34.28 & 49.60 \\
\rowcolor{oursbg}62,500 (CornStack + CoIR train) & 16.0M & \textbf{46.90} & 34.48 & 49.50 \\
125,000 (CornStack) & 32.0M & 46.88 & \textbf{34.69} & \textbf{49.95} \\
\bottomrule
\end{tabular}
\caption{Code vocabulary size ablation (single runs with static-mined CoIR negatives). Mean tokens per CoIR document: 156.9 (30k), 154.3 (62.5k), and 152.9 (125k).}
\label{tab:code-size}
\end{table}

\section{Full code benchmark tables}\label{app:code-tables}

\begin{table}[H]
\centering
\footnotesize
\setlength{\tabcolsep}{3.5pt}
\begin{tabular}{@{}lrrrrrrrrrrr@{}}
\toprule
\textbf{Model} & \textbf{Mean} & \textbf{Apps} & \textbf{CSN} & \textbf{CF-MT} & \textbf{CF-ST} & \textbf{CSN-CC} & \textbf{Contest} & \textbf{DL} & \textbf{CosQA} & \textbf{SO-QA} & \textbf{T2SQL} \\
\midrule
\rowcolor{oursbg}\textbf{blink-code-16M} & \textbf{46.82} & \textbf{6.08} & \textbf{53.59} & 51.72 & 65.87 & 51.42 & \textbf{57.31} & \textbf{38.34} & 24.34 & 64.03 & \textbf{55.45} \\
BM25 & 42.31 & 4.76 & 40.86 & \textbf{59.19} & \textbf{68.15} & \textbf{53.97} & 47.78 & 34.42 & 18.75 & \textbf{70.26} & 24.94 \\
potion-code-16M-v2 & 40.67 & 5.05 & 46.34 & 46.50 & 54.40 & 43.70 & 48.55 & 33.48 & \textbf{24.39} & 60.13 & 44.12 \\
potion-code-16M & 38.78 & 4.11 & 43.10 & 45.09 & 52.24 & 43.09 & 45.40 & 32.81 & 22.19 & 58.10 & 41.66 \\
\bottomrule
\end{tabular}
\caption{CoIR per-task nDCG@10. Apps \citep{hendrycks2021apps}; CSN: CodeSearchNet \citep{husain2019codesearchnet}; CF: CodeFeedback \citep{zheng2024opencodeinterpreter}; CSN-CC: CodeSearchNet-CCR \citep{li2024coir}; Contest \& DL: CodeTransOcean \citep{yan2023codetransocean}; SO-QA: StackOverflowQA \citep{li2024coir}; T2SQL: SyntheticText2SQL \citep{meyer2024text2sql}.}
\label{tab:code-coir}
\end{table}

\begin{table}[H]
\centering
\footnotesize
\begin{tabular}{@{}lrrrrrrr@{}}
\toprule
\textbf{Model} & \textbf{Mean} & \textbf{DS1000} & \textbf{HumanEval} & \textbf{MBPP} & \textbf{WikiSQL} & \textbf{FreshStack} & \textbf{SWE-bench} \\
\midrule
\rowcolor{oursbg}\textbf{blink-code-16M} & \textbf{34.67} & 29.17 & \textbf{64.84} & \textbf{56.75} & 30.94 & 22.92 & 3.39 \\
BM25 & 29.90 & \textbf{41.45} & 38.47 & 11.64 & \textbf{52.16} & \textbf{27.89} & \textbf{7.76} \\
potion-code-16M-v2 & 29.21 & 20.83 & 55.31 & 51.53 & 22.96 & 21.14 & 3.50 \\
potion-code-16M & 27.34 & 20.14 & 49.95 & 47.03 & 22.54 & 21.55 & 2.83 \\
\bottomrule
\end{tabular}
\caption{RTEB(Code), six public English tasks (Apps is in CoIR; Code1 is private): DS1000 \citep{lai2023ds1000}, HumanEval \citep{chen2021humaneval}, MBPP \citep{austin2021mbpp}, WikiSQL \citep{zhong2017wikisql}, FreshStack \citep{thakur2025freshstack}, and SWE-bench \citep{jimenez2024swebench}.}
\label{tab:code-rteb}
\end{table}

\begin{table}[H]
\centering
\footnotesize
\setlength{\tabcolsep}{3.5pt}
\begin{tabular}{@{}lrrrrrrrrrrrrrr@{}}
\toprule
\textbf{Model} & \textbf{Mean} & \textbf{Py} & \textbf{JS} & \textbf{TS} & \textbf{Go} & \textbf{Ruby} & \textbf{Java} & \textbf{PHP} & \textbf{C} & \textbf{C++} & \textbf{Rust} & \textbf{Swift} & \textbf{Scala} & \textbf{Shell} \\
\midrule
\rowcolor{oursbg}\textbf{blink-code-16M} & \textbf{49.58} & \textbf{53.1} & \textbf{54.5} & \textbf{54.7} & \textbf{52.6} & \textbf{54.0} & \textbf{51.7} & \textbf{50.7} & \textbf{41.4} & \textbf{41.8} & \textbf{44.2} & \textbf{49.6} & \textbf{47.5} & 48.8 \\
potion-code-16M-v2 & 46.50 & 51.6 & 51.2 & 50.5 & 49.3 & 50.6 & 49.5 & 47.2 & 37.4 & 36.4 & 43.7 & 47.8 & 44.2 & 45.0 \\
potion-code-16M & 45.06 & 49.7 & 50.1 & 49.6 & 47.2 & 49.3 & 48.3 & 46.1 & 36.5 & 34.3 & 43.8 & 47.1 & 40.6 & 43.4 \\
BM25 & 44.39 & 48.7 & 47.8 & 47.9 & 48.2 & 48.9 & 41.3 & 41.3 & 35.0 & 37.9 & 44.0 & 39.3 & 44.6 & \textbf{52.0} \\
\bottomrule
\end{tabular}
\caption{CodeEditSearch: retrieving a commit's diff from its commit message, 1,000 commits per language.}
\label{tab:code-ces}
\end{table}

\end{document}